\documentclass[11pt,oneside]{book}
\usepackage{fullpage}
\usepackage[utf8]{inputenc}
\pdfoutput=1

\usepackage{hyperref}
\newcommand{\myurl}[1]{{\small\url{#1}}}

\usepackage{enumitem} 

\newcommand{\Hex}[1]{\hspace{#1ex}}
\newcommand{\Vex}[1]{\vspace{#1ex}}

\newcommand{\mychap}[1]{\chapter*{\Vex{-5.5}\centering{#1}}
  \addcontentsline{toc}{chapter}{#1}}
\newcommand{\start}[1]{\Vex{-1}\\#1}
\newcommand{\session}[1]{{\bf #1}}
\newcommand{\topic}[1]{{\bf\small\Hex{0}#1 \Vex{0}}}
\newcommand{\titleauthor}[2]{\newpage\section*{#1}
  \addcontentsline{toc}{section}{#1}
  \addtocontents{toc}{{\em #2}\par}
  \Vex{1}
  \indent {\bf\Large \em #2}
  \Vex{-2}
  \vspace{\baselineskip}}
\newcommand{\abs}[2]{
  \titleauthor{#1}{#2}
  \subsection*{Abstract}}
\newcommand{\paper}[2]{\newpage\phantomsection 
  \addcontentsline{toc}{section}{#2}
  \addtocontents{toc}{{\em #1}\par}}
\newcommand{\rdir}{final_position_papers}

\usepackage{pdfpages}
\includepdfset{pagecommand={\thispagestyle{plain}}}

\title{
  Rigorous Knowledge and Efficient Queries for Trustworthy AI\bigskip\bigskip\\
  Proceedings of the 5th Workshop on\bigskip\\
  Logic and Practice of Programming (LPOP)
  \Vex{3}
  \bigskip\Vex{15}\\
  \Large{Held in conjunction with\\ the Federated Logic Conference (FLOC)
    \medskip\\
    Lisbon, Portugal\medskip\Vex{15}\\
    July 25, 2026 \Vex{5}\\
    Editors: David S.\ Warren, Joost Vennekens, Simon Vandevelde, and 
    Yanhong A.\ Liu}
}

\author{}
\date{}

\begin{document}

\maketitle

\tableofcontents

\mychap{Preface}
\Vex{-2}

The focus of the 2026 Logic and Practice of Programming (LPOP) workshop is again on trustworthy AI. Rigorous knowledge and efficient queries are critical for trustworthy AI, and trustworthy AI is critical to complement large language models (LLMs) that are increasingly used in people's everyday lives.

Logic-based methods have long been considered key to providing trustworthy AI. After all, the rigor of logical reasoning can provide correctness guarantees that go far beyond what other methods have to offer. In practice, however, this is not always straightforward:

\begin{itemize}
\item 

Logical conclusions are only as reliable as the formal statements they have been drawn from. Whether these formal statements are hand-written by knowledge engineers, generated from natural language descriptions, or synthesized from data, errors must be mitigated. In particular, LLMs scale up the creation of formal statements but are not trustworthy. How can we bound, reduce, eliminate, or prevent errors, and provide assurance of correctness?

\item 

With increasingly larger and more complex knowledge and larger data, efficiency of query answering becomes more critical. This has received extensive studies in many areas, including for logic rule engines, database query optimizers, constraint solvers, SAT solvers, and mathematical programming solvers. How can we perform inference and queries more efficiently, ideally with performance guarantees, and possibly helped by GPUs and TPUs?
\end{itemize}

The goal of the workshop is to bring together the best people and best languages, methods, and ideas, to discuss how to address the key challenges in supporting rigorous knowledge and efficient queries for trustworthy AI.

The workshop program consists of invited talks, presentations of position
papers, and an invited panel discussing key issues and future directions.

Potential workshop participants were invited to submit a position paper (1
or 2 pages in PDF format).
Because we aim to bring together people from a diverse range of logic,
language, and programming communities, it is essential that all talks be
accessible to non-specialists.

The program committee invited attendees based on their position paper
submissions
and attempted to accommodate presentations in ways that fit with the
broader organizational goal.  Each submitted position paper was reviewed by
at least three program committee members. All accepted papers received only
positive ratings, and most received at least two clear Accept's or even
Strong Accept's.

LPOP 2026 is a followup to four previous successful LPOP workshops held in
conjunction with the Federated Logic Conference (FLoC) in Oxford, UK in
2018; the ACM SIGPLAN conference on Systems, Programming, Languages, and
Applications: Software for Humanity (SPLASH) in Chicago, USA, Virtual, in
2020; by itself, Online, using Zoom, in 2022; and with the International
Conference on Logic Programming (ICLP) in Dallas, Texas, US in 2024.
LPOP 2018 focused on the integration of logic programming with imperative
programming. LPOP 2020 broadened to
the practical use of logic as a crosscutting discipline through many areas
of computer science.  LPOP 2022 focused on core high-level abstractions
around sets and logic rules, to help bring them to the general practice of
programming.  LPOP 2024 focused on integrating reasoning systems and their
wide range of programming models for trustworthy AI.  LPOP 2026 focuses on
rigorous knowledge and efficient queries for trustworthy AI.

LPOP 2026 includes invited talks by four distinguished researchers:
\begin{itemize}
\setlength{\itemsep}{0ex}

\item Carla P. Gomes (Cornell University, US) showcases a knowledge-centric
  AI agenda designed to overcome the hurdles from data-centric AI by
  combining first-principles reasoning with data-driven learning.

\item Fritz Henglein (University of Copenhagen, Denmark) illustrates a
  method based on algebras to create efficient algorithms and data
  structures for query processing, deep learning, and quantum computing.

\item Anil Nerode (Cornell University, US) addresses the deep connections
  and general directions of logic foundation and programming practice from
  sequential computation to distributed computation.

\item Moshe Y. Vardi (Rice University, US) argues that, in the mids of
  computer science sliding toward a data-driven discipline, good old formal
  computer science is as important as ever, despite a shift of computing
  research from academia to industry.

\end{itemize}

The program includes five presentations by authors of contributed position
papers, whose authors and titles are:
\begin{itemize}
\setlength{\itemsep}{0ex}

\item Theresa Swift -- Logic Programming and Coding Agents: New
  Opportunities within a New Paradigm

\item Pascal Hitzler and Eugene Y. Vasserman -- From Trustworthy to
  Resilient AI: Formalizing Requirements for Safe Cyber-Physical Systems
  Control

\item Luís Cruz-Filipe and Jonas Vistrup -- Achieving Trustworthy Legal AI
  using Human-Verification

\item Benjamin Grosof -- An Overview of the DARPA CODORD Program for
  Trustworthy AI

\item Benjamin Grosof -- An Overview of the DARPA CLARA Program for
  Trustworthy AI

\end{itemize}

An invited panel is organized, with focused discussions on Relationships
between Formal Models and Data-Centric Computing, chaired by David Warren
(Stony Brook University).

The idea is to bring together experts from different communities to discuss
views on how trustworthy AI systems might be developed in the coming years
with rigorous knowledge and efficient reasoning while also take advantage
of large language models (LLMs) and data-centric learning in general.

The overall organization, combining invited talks, paper presentations, and
panel discussions, is structured to encourage a deeper understanding of the
various approaches and how they might mutually interact and benefit each
other.  We hope the participants enjoy the variety of talks and
discussions!

We thank LPOP program committee members for providing timely helpful and
insightful reviews, and session chairs for facilitating the talks and
discussions.

\vspace{\baselineskip}
\begin{flushright}
July 2026 \hfill 
David S.\ Warren\\
Joost Vennekens\\
Simon Vandevelde\\
Y. Annie Liu
\end{flushright}

\mychap{Program}

\Vex{-2}
{\bf Saturday July 25, 2026}\\ 
Displayed time zone: Western European Time (Portugal \& UK)\\
\Vex{2}

\noindent
\begin{tabular}{@{}r@{~~~}p{85ex}}
9:00 & 	\session{Opening}\\
     & Joost Vennekens (Vrije Universiteit Brussel) and 
       David Warren (Stony Brook University)\\
\\
9:05--10:05 & \session{Session 1: A New Paradigm of Computer Science and Programming}\\
     & Chair: Benjamin Grosoft (DARPA)\\

\start{9:05} & \topic{Invited Talk:\newline 
               A New Paradigm – A New Computer Science?}\\
     & Moshe Vardi (Rice University)\\

\start{9:50} & \topic{Logic Programming and Coding Agents: New Opportunities within a New Paradigm}\\
     & Theresa Swift (Coherent Knowledge Systems, Inc)\\
\\
10:05--11:00 & Coffee Break\\
\\
11:00-12:00 & \session{Session 2: Logic and Models for Complex Systems}\\
     & Chair: Dale Miller (INRIA Saclay and LIX/Institut Polytechnique de Paris)\\

\start{11:00} & \topic{Invited Talk:\newline
                How Should Logic Programming Evolve
                in an Age of Distributed Computation, or\newline
                (Herbrand) is to (sequential computation) is to (logic programming)\newline
                as\newline
                (Gentzen) is to (distributed computation) is to (???)\newline
                and why}\\
     & Anil Nerode (Cornell University)\\

\start{11:45} &	\topic{From Trustworthy to Resilient AI: Formalizing Requirements for Safe Cyber-Physical Systems Control}\\
     & Pascal Hitzler and Eugene Y.\ Vasserman (Kansas State University)\\
\\
12:00-14:00 & Lunch\\
\end{tabular}

\newpage

\Vex{4}

\noindent
\begin{tabular}{@{}r@{~~~}p{85ex}}

14:00-16:00 & \session{Session 3: Rigorous Knowledge, Efficient Quries, and Trust}\\
      & Chair: Joost Vennekens (Vrije Universiteit Brussel)\\

\start{14:00} & \topic{Invited Talk:\newline
                Knowledge-Centric AI for Scientific Discovery}\\
      & Carla Gomes (Cornell University)\\

\start{14:45} & \topic{Invited Talk:\newline
                Mining Algebra for Power and Performance}\\
      & Fritz Henglein (University of Copenhagen)\\

\start{15:30} & \topic{Achieving Trustworthy Legal AI
                using Human-Verification}\\
      & Luis Cruz-Filipe (IT University of Copenhagen) and 
        Jonas Vistrup (University of Southern Denmark)\\

\start{15:45} & \topic{An Overview of the 
                DARPA CODORD Program for Trustworthy AI}\\
      & Benjamin Grosof (DARPA)\\
\\
16:00--16:30 & Coffee Break\\
\\
16:30-17:20 & \session{Session 4: Reasoning and Learning for Trustworthy AI}\\
      & Chair: David Warren (Stony Brook University)\\

\start{16:30} &	\topic{Panel Discussion:\newline
                Relationships between Formal Models and Data-Centric Computing}\\
      & Carla Gomes (Cornell University),
        Fritz Henglein (University of Copenhagen),
        Anil Nerode (Cornell University),
        Moshe Vardi (Rice University),\newline
        Chair: David Warren (Stony Brook University)\\

\start{17:00} & \topic{An Overview of the
                DARPA CLARA Program for Trustworthy AI}\\
      & Benjamin Grosof (DARPA)\\
\\
17:15 & \session{Closing}\\
      & Joost Vennekens (Vrije Universiteit Brussel) and 
        David Warren (Stony Brook University)\\
\end{tabular}

\mychap{Organization}

\section*{Generaal Chairs}
David Warren, Stony Brook University, US\\
Annie Liu, Stony Brook University, US

\section*{Program Chairs}
Joost Vennekens, Vrije Universiteit Brussel, Belgium\\
Simon Vandevelde, KU Leuven, Belgium

\section*{Program Committee}
Mario Alviano, University of Calabria, Italy\\
Marc Denecker,KU Leuven, Belgium\\
Wolfgang Faber, University of Klagenfurt, Austria\\
Michael Fisher, University of Manchester, UK\\
Gopal Gupta, UT Dallas, US\\
Michael Leuschel, Heinrich Heine University Düsseldorf, Germany\\
Michael Kifer, Stony Brook University, US\\
Kristopher Micinski, Syracuse University, US\\
Theresa Swift, John Hopkins Applied Physics Laboratory, US\\
Tuncay Tekle, Meta London, UK \\
Jan Wielemaker, CWI, The Netherlands
\vfill

\section*{LPOP Website}
\myurl{https://lpop.cs.stonybrook.edu/}

\setlength{\parskip}{.12in}
\setlength{\parindent}{0in}

\mychap{Abstracts for Invited Talks}

\abs{Knowledge‑Centric AI for Scientific Discovery}
{Carla Gomes}

Data-centric AI, exemplified by the rapid advancement of deep learning and large language models, has fueled discussions of Artificial General Intelligence. However, for scientific discovery and high-stakes decision-making, purely data-driven methods face significant limitations. These include opaque behavior with limited interpretability, restricted use of prior knowledge, and brittle performance outside the training distribution. Furthermore, these models often struggle with heavy data requirements and complex multi-objective trade-offs. I discuss a knowledge-centric AI agenda designed to overcome these hurdles. This approach combines first-principles reasoning with data-driven learning, integrating prior scientific knowledge with data to produce interpretable and informed recommendations. I will discuss recent work in computational sustainability, highlighting how this framework facilitates discovery, prediction, and decision-making in high-stakes environments.

\subsection*{Bio}

Carla Gomes is the Ronald C. and Antonia V. Nielsen Professor of Computing and Information Science, the director of the Institute for Computational Sustainability at Cornell University, and co-director of the Cornell University AI for Science Institute. Gomes received a Ph.D. in computer science in artificial intelligence from the University of Edinburgh. Her research area is Artificial Intelligence with a focus on large-scale constraint reasoning, optimization, and machine learning. Recently, Gomes has become deeply immersed in research on scientific discovery for a sustainable future and, more generally, in research in the new field of Computational Sustainability. Computational Sustainability aims to develop computational methods to help solve some of the key environmental, economic, and societal challenges to help put us on a path toward a sustainable future. Gomes was the lead PI of two NSF Expeditions in Computing awards. Gomes has (co-)authored over 200 publications, which have appeared in venues spanning Nature, Science, and a variety of conferences and journals in AI and Computer Science, including several best paper awards. Gomes was named the “most influential Cornell professor” by a Merrill Presidential Scholar (2020). Gomes was also the recipient of the Association for the Advancement of Artificial Intelligence (AAAI) Feigenbaum Prize (2021) for “high-impact contributions to the field of artificial intelligence, through innovations in constraint reasoning, optimization, the integration of reasoning and learning, and through founding the field of Computational Sustainability, with impactful applications in ecology, species conservation, environmental sustainability, and materials discovery for energy” and of the 2022 ACM/AAAI Allen Newell Award, for contributions bridging computer science and other disciplines. Gomes is a Schmidt AI2050 Senior Fellow, a Fellow of the Association for the Advancement of Artificial Intelligence (AAAI), a Fellow of the Association for Computing Machinery (ACM), and a Fellow of the American Association for the Advancement of Science (AAAS).

\abs{Mining Algebra for Power and Performance}
{Fritz Henglein}
 
What do query processing, deep learning and quantum computing have in common?  They can be formulated and generalized as dealing with linear operators over spaces such as free (semi)modules and Hilbert spaces, with associated classical algebras such as Boolean, associative and tensor algebras.  The algebras have universal equational properties that can be exploited at run time by judicious simplification.  Part of the trick is resisting the temptation to normalize data to a normal form, but employing symbolic operators that not only delay evaluation (as in lazy evaluation), but act differently depending on the context in which they occur at run time.  The challenge then is when and how much to simplify, which data structures to use, and how to analyze the algorithmic consequences.

We illustrate this methodology by applying it to\Vex{-1.5}
\begin{itemize}
\setlength{\itemsep}{1ex}

\item 
relational first-order logic based query evaluation, where we show that it is easy to program worst-case optimal joins on in-memory data that are secure against algorithmic complexity attacks, require few lines of code in Python or Haskell and perform quite well compared to even highly advanced and mature query compilers and database systems; 

\item
automatic differentiation (AD), where it leads to a DSL for compactly representing linear operators and computing their adjoints for reverse-mode AD.  
\end{itemize}\Vex{-1.5}

We will hint at other applications that we have developed in this fashion, from quantum circuit simulation to greenwashing-proof virtual energy sourcing. And we will encourage participants to think of more cases where this may be a (potentially revisionist) way of formulating their underlying methodology. 

\subsection*{Bio}

Fritz Henglein is Professor of Programming Languages and Systems at DIKU, the Department of Computer Science at the University of Copenhagen (UCPH) .  His research interests and contributions are in semantic, logical and algorithmic aspects of programming languages, including functional, differential, probabilistic and algebraic programming; type systems and program analysis; domain-specific languages; digital contracts, reporting and analytics; smart contracts and distributed ledger technology; and applications of these (finance, ERP systems, health, bioinformatics, individualized medicine, etc).  He has headed various committees, from scientific conferences (e.g. POPL) to the Danish Innovation Network on Finance IT.  Among other professional positions, he is an editor at the Journal of Functional Programming, member of IFIP Working Groups 2.1 and 2.8, and a Mercator Fellow.

\titleauthor{How Should Logic Programming Evolve
in an Age of Distributed Computation, or\\
(Herbrand)\,is~to\,(sequential~computation)\,is~to\,(logic~programming)\\
as\\
(Gentzen) is to (distributed computation) is to (???)\\
and why}
{Anil Nerode}

\subsection*{Bio}
 
Anil Nerode is Goldwin Smith Professor of Mathematics and Computer Science at Cornell University. He is “a pioneer in mathematical logic, computability, automata theory, and the understanding of computable processes, both theoretical and practical for over half a century, whose work comes from a venerable and distinguished mathematical tradition combined with the newest developments in computing and technology.”

His 58 Ph.D.’s and their students occupy many major university and industrial positions world-wide in mathematics, computer science, software engineering, electrical engineering, etc. He and Wolf Kohn founded the discipline of hybrid systems in 1992 which has become a major area of research in mathematics, computer science, and many branches of engineering. Their work on modeling control of macroscopic systems as relaxed calculus of variations problems on Finsler manifolds is the ground for their current efforts in quantum control and artificial photosynthesis. His research has been supported consistently by many entities, ranging from NSF (50 years) to ADWADC, AFOSR, ARO, USEPA, etc. He has been a consultant on military development projects since 1954. He received his Ph.D. in Mathematics from the University of Chicago under Saunders MacLane (1956).

\bigskip\noindent
(Sources: \url{https://intelligence.org/2014/03/26/anil-nerode/}\\ and \url{https://www.mathgenealogy.org/id.php?id=6458})

\abs{A New Paradigm – A New Computer Science?}
{Moshe Vardi}

75 years after the birth of computing as a discipline with the founding of the Association for Computing Machinery, we seem to be witnessing a Kuhnian paradigm shift in computer science. The old paradigm of computer science as a science of formal models seems to be out, and a new paradigm of computer science as a data-driven discipline is in.

I argue that the paradigm-shift paradigm has been overplayed. In reality, scientific paradigms glide rather than shift.  Good old formal computer science is as important as ever.

But there has been a paradigm shift in how computing research is being carried out. The center of gravity in computing research used to be in academia, where its goal was to contribute to the common good. Today this center of gravity moved to industry, where its goal is to maximize corporate profits.

\subsection*{Bio}

Moshe Y. Vardi is a University Professor and the George Distinguished Service Professor in Computational Engineering at Rice University. He is also Fellow for Science and Technology Policy at the Baker Institute for Public Policy. He is the recipient of three IBM Outstanding Innovation Awards, the ACM SIGACT Goedel Prize, the ACM Kanellakis Award, the ACM SIGMOD Codd Award, the Blaise Pascal Medal, the IEEE Computer Society Goode Award, the EATCS Distinguished Achievements Award, the Southeastern Universities Research Association's Distinguished Scientist Award, the ACM SIGLOG Church Award, the Knuth Prize, the ACM Allen Newell Award, and IEEE Norbert Wiener Award for Social and Professional Responsibility. He is the author and co-author of over 750 papers, as well as two books: Reasoning about Knowledge and Finite Model Theory and Its Applications. He is a Fellow of the American Association for the Advancement of Science, the American Mathematical Society, the Asia-Pacific Artificial Intelligence Association, the Association for the Advancement of Artificial Intelligence, the Association for Computing Machinery, the European Association for Theoretical Computer Science, the Institute for Electrical and Electronic Engineers, and the Society for Industrial and Applied Mathematics. He is a member of the US National Academy of Engineering and National Academy of Science, the American Academy of Arts and Science, the Royal Society of London, the European Academy of Science, and Academia Europaea. He is the recipient of ten honorary titles. He is currently a Senior Editor of the Communications of the ACM, after having served for a decade as Editor-in-Chief.

\mychap{Refereed Position Papers}

\paper{Theresa Swift}{Logic Programming and Coding Agents: 
  New Opportunities within a New Paradigm}
\includepdf[lastpage=5, pages=1-last, offset=0 1cm, scale=1.12, pagecommand={\thispagestyle{plain}}]{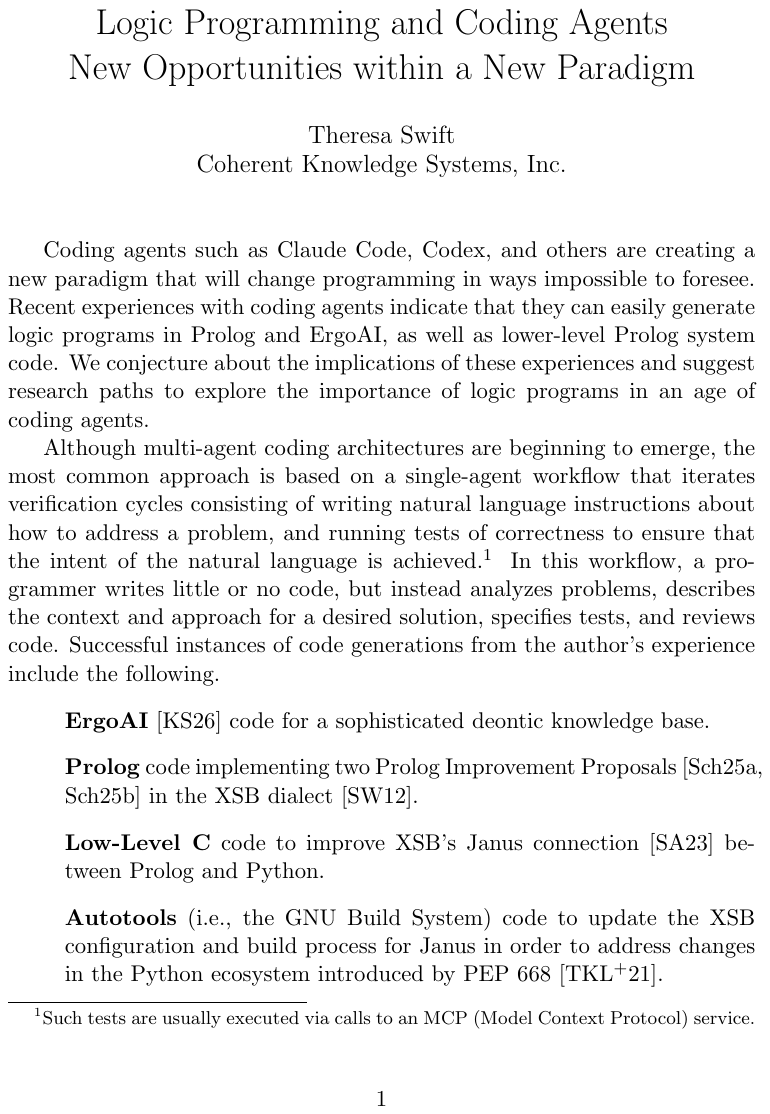}

\paper{Pascal Hitzler and Eugene Y. Vasserman}{From Trustworthy to
  Resilient AI: Formalizing Requirements for Safe Cyber-Physical Systems Control}
\includepdf[lastpage=2, pages=1-last, offset=0 0.7cm, scale=0.98, pagecommand={\thispagestyle{plain}}]{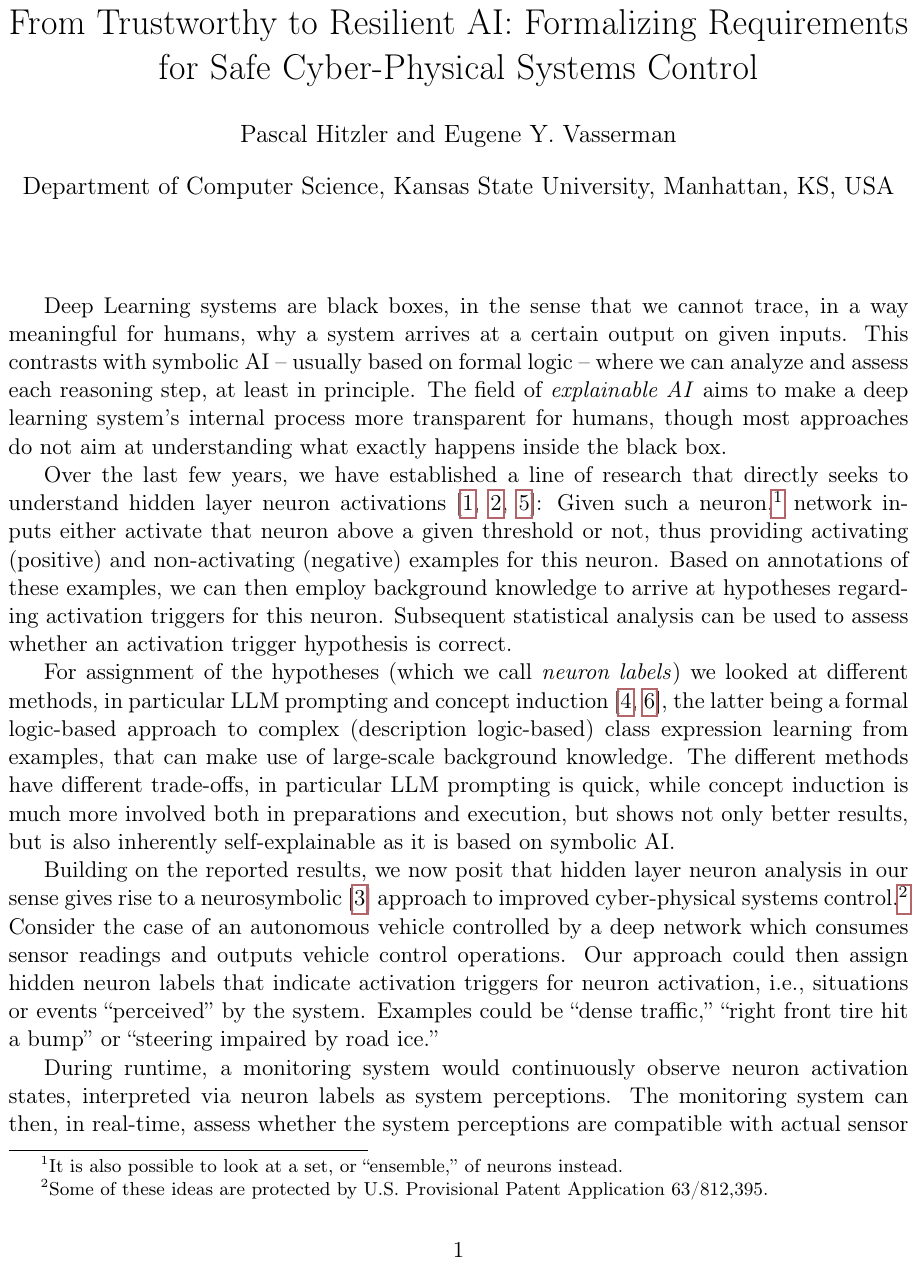}

\paper{Lu´ıs Cruz-Filipe and Jonas Vistrup}{Achieving Trustworthy Legal AI
  using Human-Verification}
\includepdf[lastpage=3, pages=1-last, offset=0 0.3cm, scale=0.971, pagecommand={\thispagestyle{plain}}]{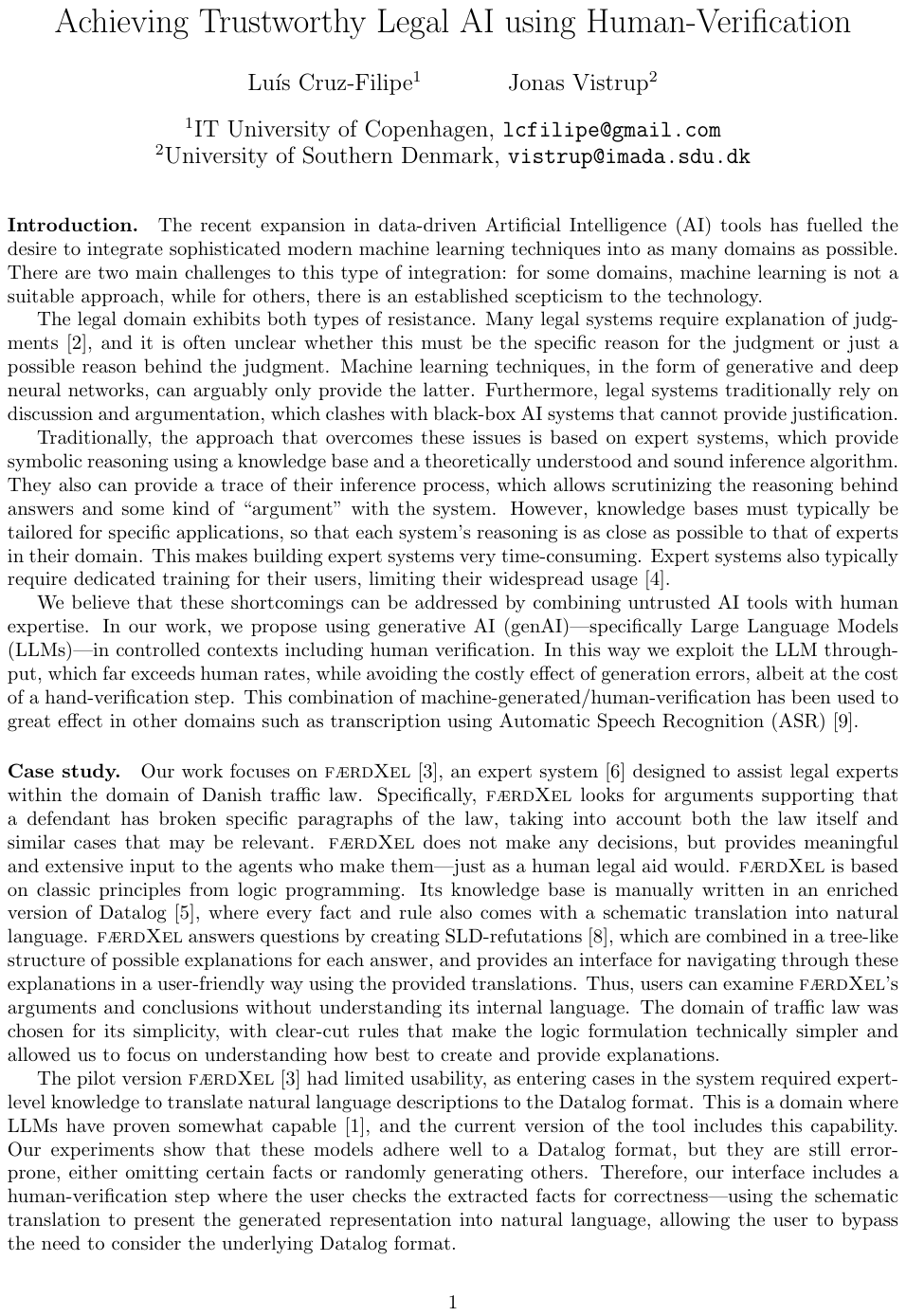}

\paper{Benjamin Grosof}{An Overview of the DARPA CODORD Program 
  for Trustworthy AI}
\includepdf[lastpage=2, pages=1-last, offset=-8 0.3cm, scale=0.98, pagecommand={\thispagestyle{plain}}]{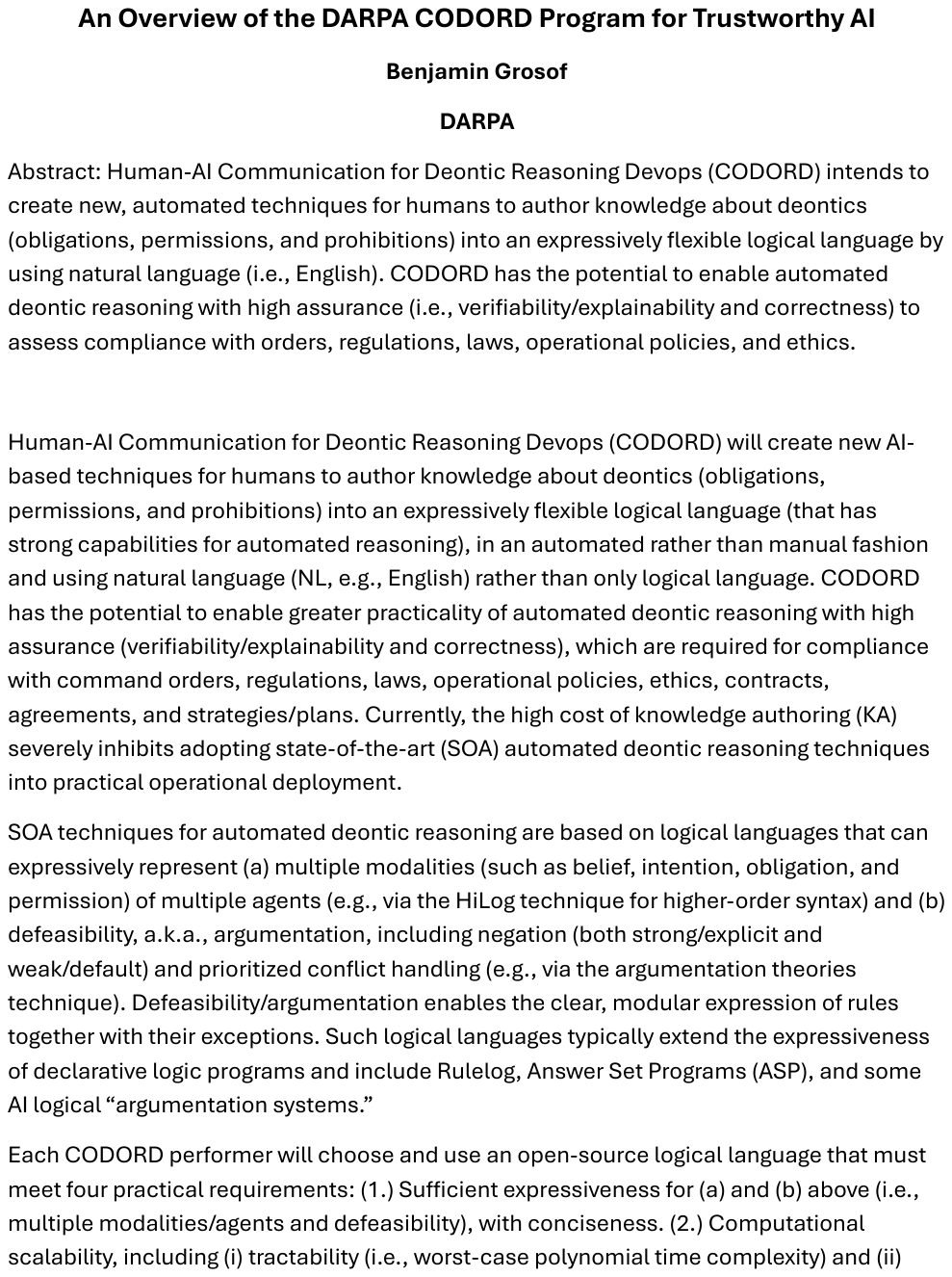}

\paper{Benjamin Grosof}{An Overview of the DARPA CLARA Program
  for Trustworthy AI}
\includepdf[lastpage=2, pages=1-last, offset=-8 0.3cm, scale=0.98, pagecommand={\thispagestyle{plain}}]{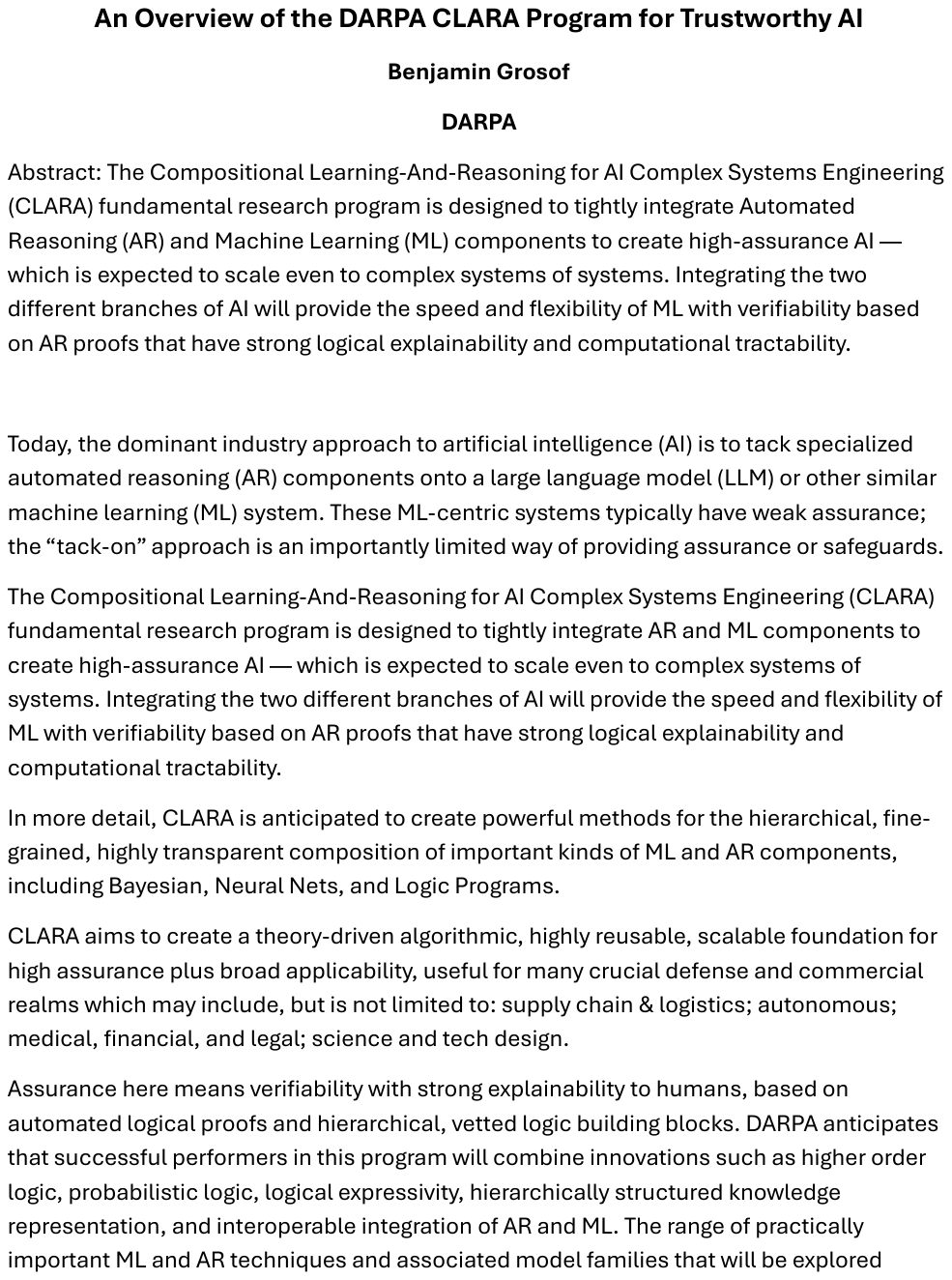}

\end{document}